\documentclass[conference]{IEEEtran}
\IEEEoverridecommandlockouts

\usepackage{cite}
\usepackage{amsmath,amssymb,amsfonts}
\usepackage{algorithmic}
\usepackage{graphicx}
\usepackage{textcomp}
\usepackage{xcolor}
\usepackage{hyperref}
\usepackage{booktabs}
\usepackage{float}

\def\BibTeX{{\rm B\kern-.05em{\sc i\kern-.025em b}\kern-.08em
    T\kern-.1667em\lower.7ex\hbox{E}\kern-.125emX}}
\begin{document}

\title{Controlling Robot Behavior at Inference Time: Weights based SAE steering in Vision Language Action models
}

\author{
\IEEEauthorblockN{
Sweta Jena\textsuperscript{*},
Shruthi Muthukumar\textsuperscript{*},
Adithya Casichetty Addepalli,
Likhit Bhogadi,
Ronit Jalihal,
Hemang Jain,\\
Ponnurangam Kumaraguru
}
\IEEEauthorblockA{
Department of Computer Science \\
International Institute of Information Technology Hyderabad \\
Hyderabad, India
}
\thanks{\textsuperscript{*}Equal contribution.}
\thanks{Correspondence: \url{sweta.jena@research.iiit.ac.in}, \url{shruthi.muthukumar@research.iiit.ac.in}.}

}

\maketitle

\begin{abstract}
Vision Language Action (VLA) models map multimodal inputs to robot actions, yet their interpretability remains critically underexplored (unlike in LLMs and VLMs) despite the direct physical consequences of failures. Furthermore, the scarcity of robotics data constrains conventional interpretability methods. We address both challenges via inference-time steering. We apply a Sparse Autoencoder (SAE) based steering method that operates directly on weight vectors rather than activations, disentangling polysemantic features to precisely amplify target concepts without additional training data. Using OpenVLA-Libero10 on long-horizon tasks, we first benchmark prompt based and prior weight space steering baselines. Our proposed SAE based steering reduces execution time by \textbf{0.5-1.42 seconds} and improves task success at certain steering strengths on LIBERO-10 for the concept \textit{fast}. Our work establishes the effectiveness of SAE-based weight-space steering framework for VLA models and surfaces fundamental asymmetries in concept controllability, offering key insights for safe, interpretable robot deployment. The code is available  \href{https://github.com/sweta-98/RSAI_VLA_interp}{here}.
\end{abstract}


\section{Introduction}
Vision Language Action (VLA) models have emerged as a promising paradigm for embodied AI, enabling robots to map visual observations and natural language instructions directly to low-level control actions~\cite{kim2024openvla,kim2025fine}. Despite their versatility across physical manipulation tasks, a critical question remains underexplored: \textit{how do VLA models internally encode linguistic concepts when generating robot actions?} Unlike LLMs, whose failures produce incorrect text, VLA failures may manifest as unsafe physical behaviors, making interpretability safety-critical.

Recent work has shown that FFN value vectors in transformers encode interpretable motion-relevant concepts ~\cite{haon2025mechanistic}. A fundamental challenge in VLA interpretability is the scarcity of large, diverse robot demonstration datasets, which limits activation-based approaches that require the same to identify and steer based on concept representations. Weight-space steering sidesteps this bottleneck entirely: by operating directly on the FFN weight vectors, it enables inference-time concept control without any additional data collection. However, individual FFN neurons are often polysemantic - encoding multiple unrelated concepts simultaneously, making direct interventions unreliable and difficult to control precisely.

We propose a three-stage framework for precise concept steering in VLA models. We first benchmark two baselines: \textbf{(i)} prompt-based adverbial steering, augmenting task instructions with modifiers such as ``quickly'' or ``slowly'', and \textbf{(ii)} direct FFN weight-space steering following~\cite{haon2025mechanistic}. We then introduce our main method closely following~\cite{gur2025precise}: an \textbf{SAE-based steering method} that decomposes polysemantic FFN neurons into monosemantic features via a Matryoshka Sparse Autoencoder, identifies concept-aligned features through LM-head vocabulary projection, and selectively amplifies them at inference time---entirely without additional training data. Concurrent work~\cite{swann2026sparse} applies SAEs to VLA activation vectors; our method instead operates directly on weight vectors, requiring no auxiliary datasets.

We evaluate all methods on OpenVLA-Libero10~\cite{kim2024openvla} across long-horizon manipulation tasks on LIBERO-10. Our contributions are:
\begin{itemize}
    \item SAE-based weight-space steering framework that disentangles polysemantic FFN weights for interpretable, training-free concept control.
    \item Empirical demonstration of steering across motion-based concepts for \textit{fast} yields a \textbf{0.5-1.42 second reduction} in execution time and \textbf{varying improvement} in task success rate (depending on steering strength) on LIBERO-10.
    \item Feature visualization covering OpenVLA across the final four layers.
\end{itemize}

\begin{figure*}[t]
    \centering
    \includegraphics[width=\textwidth]{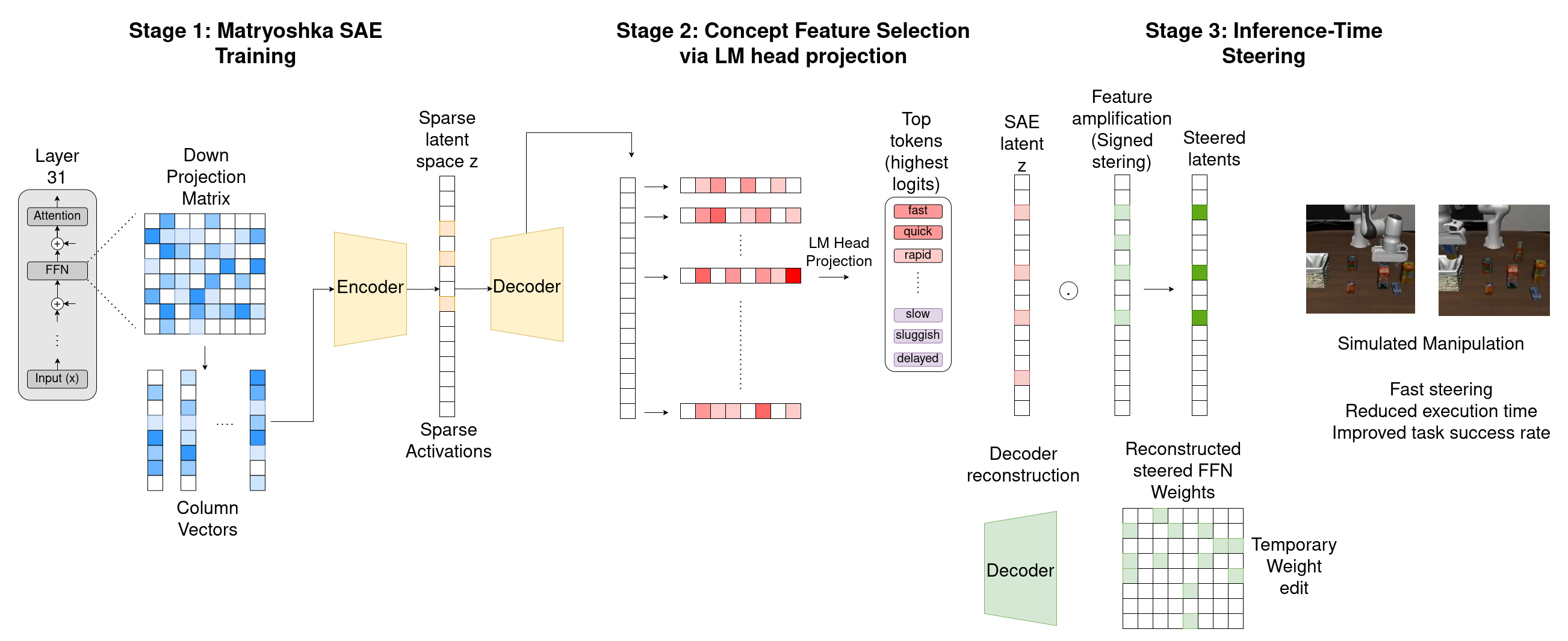}
    \vspace{-9mm}
    \caption{Overall Methodology}
    \vspace{-5mm}
    \label{fig:methodology_figure}
\end{figure*}

\section{Related Works}

\paragraph{Interpretability and Steering in VLA models.} VLA models map visual observations and language instructions directly to robot actions, but their internal representations remain difficult to interpret or control \cite{mitra2025mechanistic}, \cite{buurmeijer2026observing}. Recent work \cite{haon2025mechanistic} introduces a framework for analyzing VLA internals and steering behavior through activation interventions. The method projects FFN vectors into vocabulary space \cite{geva2021transformer} to identify semantic directions such as speed or direction and modulates the corresponding activations at inference time to influence robot actions.

\paragraph{Concept-Level Editing and Sparse Feature Disentanglement.}\cite{gur2025precise} introduces a framework for identifying and removing conceptual knowledge directly within model parameters. The method first decomposes MLP parameter vectors into interpretable features, then identifies directions associated with a target concept and edits them to suppress the concept while preserving unrelated knowledge.

\section{Methodology}

\subsection{Baseline: Prompt Based Steering}

As an initial baseline, we explore prompt-based behavioral modulation. Task instructions are augmented with descriptive adverbial modifiers, with the intuition that the VLA's language encoder encodes such modifiers in its internal representations, propagating their effect to downstream action predictions. For example, \textit{``pick up the cup''} becomes \textit{``pick up the cup slowly''}. We experiment with the modifiers: \textit{quick}, \textit{rapid}.

\subsection{Baseline: Weight-Space Steering of FFN Representations}

We adopt a weight-space steering approach based on the FFN structure of transformer layers, following prior work by \cite{haon2025mechanistic}. Given an input representation $x \in \mathbb{R}^{d_{\text{model}}}$, the FFN can be written as:
\begin{equation}
\mathrm{FFN}(x) = W_{\text{down}} \, f_\theta(x)
\end{equation}
where $f_\theta(x)\in\mathbb{R}^{d_{\mathrm{ff}}}$ are the intermediate activations, and $W_{\text{down}} \in \mathbb{R}^{d_{\text{model}} \times d_{\text{ff}}}$ is the down-projection matrix.

Let $w_i \in \mathbb{R}^{d_{\text{model}}}$ denote the $i$-th column of $W_{\text{down}}$. The FFN output can be expressed as:
\begin{equation}
\mathrm{FFN}(x) = \sum_{i=1}^{d_{\text{ff}}} f_\theta^{(i)}(x) \, w_i
\end{equation}

This formulation interprets the FFN output as a linear combination of fixed \emph{value vectors} (down-projection vectors) $w_i$, weighted by input activations.

We analyze FFN semantics by projecting value vectors (columns of $W_{\text{down}}^{(\ell)}$) into vocabulary space via the LM head, $\ell_i^{(\ell)} = W_{\text{lm}}\, w_i^{(\ell)}$, and extracting top-$k$ tokens as interpretable concept descriptors. To steer toward a target concept $c$, we construct a concept vector $v_c$ from modifier embeddings, rank value vectors by cosine similarity,
\begin{equation}
\text{sim}((\ell,i), c) = \frac{\ell_i^{(\ell)} \cdot v_c}{\|\ell_i^{(\ell)}\| \, \|v_c\|},
\end{equation}
and modulate the top-$p$ activations in middle-to-late layers during inference—either by replacement ($a_i' = \alpha$) or scaled modulation ($a_i' = \alpha\, a_i$). While effective, individual vectors are often polysemantic, risking unintended side effects.

\subsection{SAE-based steering}

Inspired by recent concept-level interpretability and steering work with MLP weight vectors \cite{gur2025precise}, we use a three-stage pipeline: (i) train a Matryoshka Sparse Autoencoder (SAE) \cite{bussmann2025learning} on the final layer MLP, (ii) identify concept-linked SAE features by projecting decoder directions into vocabulary space through the language-model head, and (iii) amplify the concept during inference by reconstructing steered MLP weights from the modified SAE activations.
SAEs are well-suited for this task because their sparsity constraint encourages each latent feature to capture a single, coherent concept, thus reducing the polysemanticity inherent in raw MLP neurons where unrelated concepts are superimposed. This yields a ``clean'' decomposition of the MLP layer, thus enabling targeted editing instead of inadvertently perturbing unrelated concepts.

\subsubsection{Stage 1- Matryoshka SAE Training}
We treat each column of the MLP down-projection $W_{\mathrm{down}} \in \mathbb{R}^{d_{\mathrm{model}} \times d_{\mathrm{ff}}}$ as a training sample and fit a Matryoshka SAE~\cite{bussmann2025learning} with encoder $E$ and decoder $D$ on the last layer (we also try this for the penultimate layer separately), ensuring basis-compatibility for the vocabulary projection in Stage 2.

\subsubsection{Stage 2- Concept Feature Selection via LM head projection}
For each SAE feature $f$, we take the decoder direction $d_f \in \mathbb{R}^{d_{\mathrm{model}}}$ and project it through the LM head:
\[
\ell_f = W_{\mathrm{lm}} d_f + b_{\mathrm{lm}} \in \mathbb{R}^{|V|}.
\]

We define a target lexicon $\mathcal{C}_{\mathrm{fast}}$ of the target concept ``fast'' and its close synonyms. A feature is marked concept-relevant if at least $m$ (we consider 1) of its top- or bottom-$k$ (we consider 10) projected tokens appear in $\mathcal{C}_{\mathrm{fast}}$, yielding positive and negative candidate sets $\mathcal{F}^{+}$ and $\mathcal{F}^{-}$.

\subsubsection{Stage 3- Inference-Time Steering}
First, the MLP neuron weight vectors are encoded into the SAE latent space,
\[
Z = E(W_{\mathrm{down}}^\top) \in \mathbb{R}^{d_{\mathrm{ff}} \times F},
\]
where \(F\) is the SAE dictionary size. We obtain the static concept feature mask \(m \in \mathbb{R}^{F}\), where
\[
m_f = \begin{cases} +\alpha & f \in \mathcal{F}^{+} \\ -\alpha & f \in \mathcal{F}^{-} \\ 0 & \text{otherwise,} \end{cases}
\]
with scale $\alpha > 0$.
We decompose the SAE activations into steered and unmodified components: $Z^{\mathrm{steer}} = Z \odot m$, $Z^{\mathrm{original}} = Z \odot (1-\mathbf{1}_{m\neq 0})$,
where \(\odot\) denotes element-wise multiplication and \(\mathbf{1}_{m\neq 0}\) is an indicator vector that is \(1\) for selected
concept features and \(0\) otherwise. Thus,
\(Z^{\mathrm{steer}}\) contains only the selected concept-related features,
scaled by \(\pm\alpha\), while
\(Z^{\mathrm{original}}\) contains all remaining SAE features unchanged.
At each forward pass, a dynamic sign $s_i = \operatorname{sign}(\sum_{b,t} h_{b,t,i})$ (where $b$ is the batch size and $t$ is the number of tokens) is computed from the the input activation (determined at inference time), and the steered neuron activation is
\[
\tilde{z}_i = Z^{\mathrm{original}}_i + s_i\, Z^{\mathrm{steer}}_i,
\]
from which a temporary steered weight matrix $\tilde{W}_{\mathrm{mlp}} = D(\tilde{Z})$ is reconstructed and applied only for that forward pass. This amplifies ``fast''-associated latent directions while leaving the remaining functional subspace intact.
Fig.~\ref{fig:methodology_figure} explains the Weights based SAE steering.
The methodology is slightly different from \cite{gur2025precise} in two ways: 1) we  modify the steering formulation for amplification of the target concept as opposed to erasure, 2) the MLP vectors to edit are determined at inference time depending on the overall neuron sign.

\section{Experiments}
\textbf{Setup.} We evaluate all methods for the model \href{https://huggingface.co/openvla/openvla-7b-finetuned-libero-10}{OpenVLA-Libero10} on the \textbf{LIBERO-10} \cite{liu2023libero} Long Horizon benchmark. We perform 5 independent trials per task to account for execution variance. The base model is evaluated under consistent inference settings using a fixed random seed for reproducibility.

\textbf{SAE Training.} The Matryoshka SAE is trained on layers 28--31 (separately) for 100 epochs; we utilize layer 31 for all subsequent steering experiments due to its basis alignment with vocabulary space. We release a comprehensive collection of all trained Sparse Autoencoders (SAEs) used in our experiments \href{https://huggingface.co/collections/SwetaJena/openvla-saes}{here}.

\textbf{Steering Evaluation.} To assess steering efficacy, we sweep the steering strength parameter, $\alpha$. We evaluate the ``fast'' concept across a broad range ($\alpha \in [11, 39]$) and a window of ($\alpha \in [15, 25]$) for the ``slow'' concept.

\begin{table*}[htbp]
\caption{OpenVLA-Libero10 SAE steering (layer 31): Task Performance by Strength across 10 tasks - Concept Fast (5 trials per task)}
\vspace{-4pt}
\centering
\small
\renewcommand{\arraystretch}{0.97}
\begin{tabular}{c c c c c}
\toprule
\footnotesize
\textbf{Strength} &
\textbf{Success (\%)} &
\textbf{Avg. Time (s)} &
\textbf{Avg. Reduction (s)} &
\textbf{Max Reduction (s)} \\
\midrule
0 (unsteered) & 46 & 10.54 &        &      \\
11 & 60 & 9.32  & 1.21   & 4.57 \\
13 & 52 & 9.9   & 0.633  & 3.47 \\
15 & 62 & 9.56  & 0.97   & 4.74 \\
17 & 52 & 8.81  & \textbf{1.4244} & 5.97 \\
19 & 54 & 9.99  & 0.546  & 2.95 \\
21 & 56 & 9.42  & 1.117  & \textbf{6.27} \\
23 & 46 & 9.2   & 0.51   & 5.05 \\
25 & 56 & 9.49  & 1.046  & 3.46 \\
27 & 46 & 9.53  & 0.5422 & 4.12 \\
29 & 58 & 10.04 & 0.5    & 3.03 \\
31 & 38 & 9.49  & 0.7389 & 5.21 \\
33 & 26 & 10.31 & -0.0811  & 5.07 \\
35 & 0  & 0     & NA       & NA \\
37 & 0  & 0     & NA      & NA \\
39 & 0  & 0     & NA       & NA \\
\bottomrule
\end{tabular}
\label{tab:performance}
\end{table*}

\begin{table*}[htbp]
\caption{OpenVLA-Libero10 SAE steering (layer 31): Task Performance by Strength across 10 tasks - Concept Slow (5 trials per task)}
\vspace{-4pt}
\centering
\small
\renewcommand{\arraystretch}{0.97}
\begin{tabular}{c c c c c}
\toprule
\footnotesize
\textbf{Strength} &
\textbf{Success (\%)} &
\textbf{Avg. Time (s)} &
\textbf{Avg. Increase (s)} &
\textbf{Max Increase (s)} \\
\midrule
0 (unsteered)  & 46 & 10.54  &        &      \\
15 & 66 & 11.955 & 1.42   & 5.6  \\
18 & 53 & 10.834 & 0.299  & 6.16 \\
$\geq 20$ & 0 & 0 & NA & NA \\
\bottomrule
\end{tabular}
\label{tab:performance_small}
\end{table*}

\begin{figure}[htbp]
    \centering
    \includegraphics[width=\columnwidth]{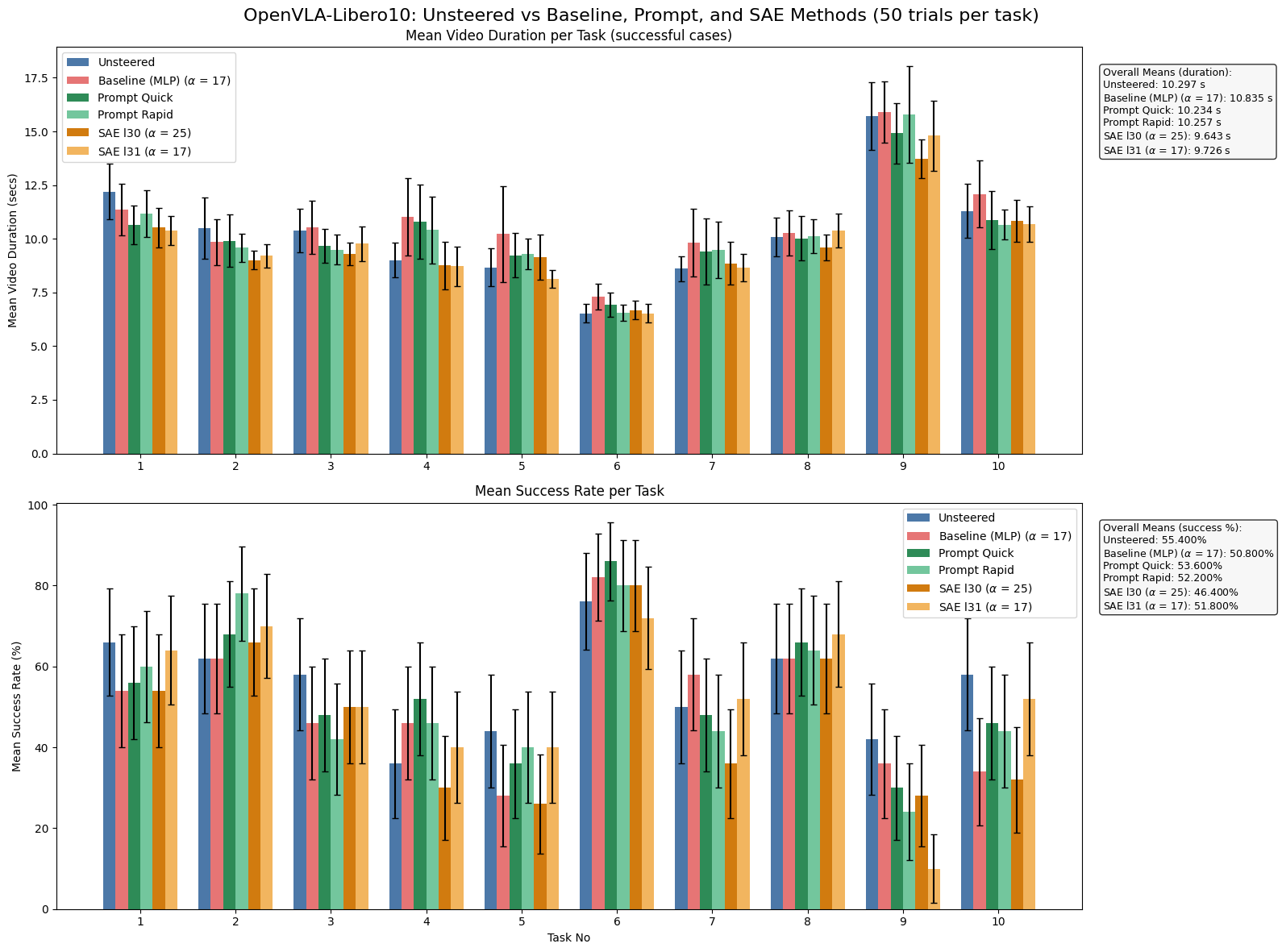}
    \vspace{-7mm}
    \caption{Comparison of different steering methods in OpenVLA-Libero10 for the concept 'Fast': Unsteered vs Baseline (MLP-steered) vs Prompt-steered (appending `quickly' or `rapidly') vs SAE-steered. Layer steered is indicated in the legend (eg., l31 for layer 31). The time duration is measured on successful tasks only.}
    \vspace{-5mm}
    \label{fig:method_compare}
\end{figure}

\section{Results}

We steer for target concepts such as `Fast' and `Slow'. As shown in Fig.~\ref{fig:method_compare}, we compare the average success rates and time  duration for `Fast' steering. Since we are steering for the concept `Fast', we expect the time duration (on successful trials) to be lesser than that of the unsteered model. We see that for prompt based steering, the average success rate drops, and for MLP based steering (baseline), the average time duration increases instead of decreasing.
We see that with last-layer SAE steering, the time duration reduces by 0.571 seconds on average across different tasks (multiple trials). We also see a reduction in time by 0.654 seconds with penultimate layer (layer 30) SAE steering. However, for both layers, we see variation across all the tasks wherein the time duration increases for certain tasks.
Additionally, we also see the average success rate for many tasks increasing for SAE steering. We are unsure as to why this is the case since we expect the success rate to drop post-steering. One possible hypothesis is that the SAE acts as a denoiser, thereby reducing any learned noise in the MLP parameters.

As shown in Table~\ref{tab:performance} and Table~\ref{tab:performance_small}, we also do a detailed analysis of steering strengths for the concepts `Fast' and `Slow'. We measure the average time across tasks (including successful trials only) as well as the maximum increase/decreased across tasks for a given steering strength. For the `fast' sweep, we see the most reduction in time at strength 17 with a reduction of \textbf{1.42 seconds}.

\begin{figure}[htbp]
    \centering
    \includegraphics[width=0.9\linewidth]{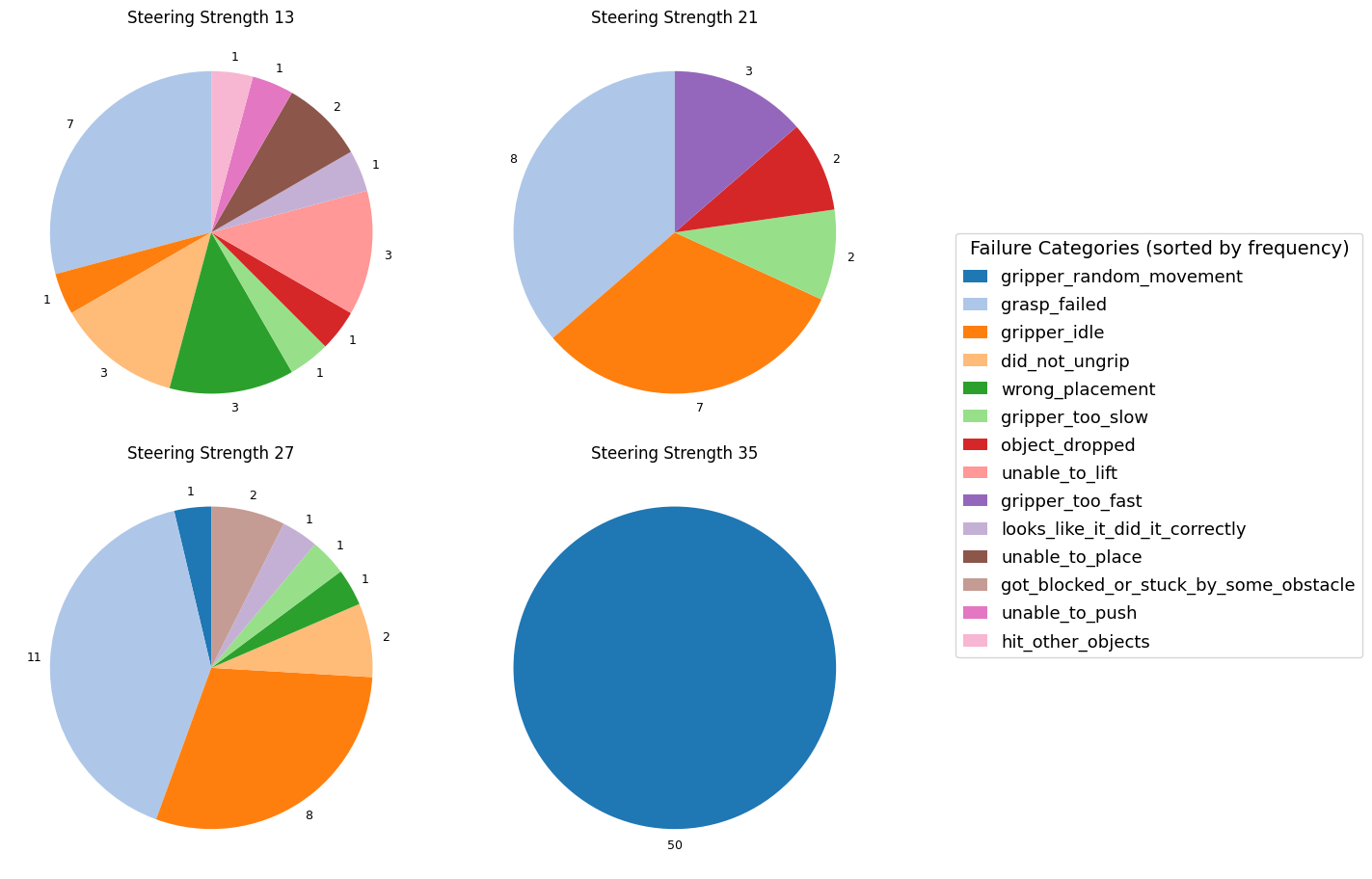}
    \vspace{-4mm}
    \caption{Distribution of failure categories across steering strengths. Model: OpenVLA-Libero10, SAE Steering (layer 31), Target concept: Fast}
    \vspace{-4mm}
    \label{fig:failure_pie}
\end{figure}

Additionally, we perform a a detailed failure analysis (human evaluation) across steering strengths, as shown in Fig.~\ref{fig:failure_pie}. In general, a variety of broad failure categories were observed. At lower steering magnitudes, failures remain relatively diverse and often preserve partial task structure. As the steering coefficient increases, failures become increasingly dominated by repetitive and degenerate behaviors. Grasp failure is the most common cause of failure across steering strengths. Gripper being idle was a failure cause which also increased at higher steering strengths, primarily because higher speeds caused trouble in the precise positioning of the gripper around the object. At steering strength 35, the model collapses and the gripper arm starts doing random movements.

To facilitate analysis of learned representations, we develop an interactive visualization tool for inspecting the semantic structure of the SAE decoder directions, similar to \cite{grant2026not}. Check the codebase for details.

\section{Conclusion, Limitations, and Future Work}

We present a framework for inference-time concept steering in VLA models via SAE-based weight-space editing, requiring no additional training data. While our method successfully steers behavioral attributes such as execution speed: achieving a 0.5--1.42 second reduction and improvement in task success rate at certain steering strengths for \textit{fast} steering, behavioral changes remain modest in magnitude and inconsistent across tasks. The observed increase in success rate under steering is itself an open question warranting further investigation.

A key limitation is an asymmetry in concept controllability: steering for \textit{fast} is robust across a broad operational range, whereas steering for \textit{slow} produces reliable deceleration only within a narrow window of coefficients (15--18), with behavioral collapse outside it. This asymmetry has direct safety implications -- miscalibrated interventions intended to make a robot more cautious may instead destabilize its behavior entirely, manifesting as unsafe physical actions rather than benign errors.

Future work should explore alternative disentanglement methods beyond SAEs, and whether steering in the visual encoder space produces complementary behavioral effects, and develop principled criteria for selecting steering strength to avoid instability.

\bibliographystyle{IEEEtran}
\bibliography{IEEEexample}

\newpage
\onecolumn
\appendix

\subsection{SAE training on Layer 31 FFN weights}

\label{sec:sae_training}
\begin{figure}[!htbp]
    \centering
    \includegraphics[width=\columnwidth]{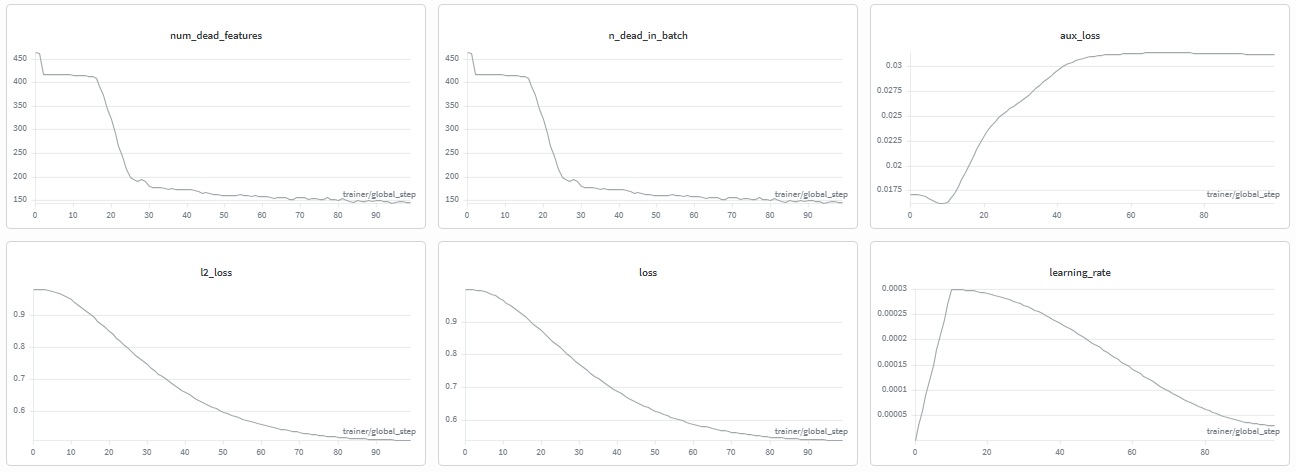}
    \caption{Training plots of the Matryoshka SAE (last layers of OpenVLA-Libero10). We show reconstruction loss, auxiliary  loss, number of dead features, and learning rate schedule over training steps. The model(OpenVLA-libero10) exhibits stable convergence, rapid feature utilization, and effective sparsity enforcement.}
    \label{fig:training_dynamics}
\end{figure}

Fig.~\ref{fig:training_dynamics} shows training plots of the Matryoshka SAE. The figure exhibits stable convergence : the $\ell_2$ reconstruction mean loss asymptotes near 0.5, while the auxiliary loss stabilizes after an initial increase. This reinforces sparsity. Feature utilization is rapid and stable - number of dead features drops sharply early in training before plateauing at 150.

\subsection{Weight-Space Steering of FFN Representations}
\label{sec:weight_based_baseline}
\paragraph{Vocabulary Projection and Feature Extraction.}
To analyze the semantic content of value vectors, we project them into the vocabulary space using the language model (LM) head.

For a given transformer layer $\ell$, let $W_{\text{down}}^{(\ell)} \in \mathbb{R}^{d_{\text{model}} \times d_{\text{ff}}}$ denote the down-projection matrix, and let $W_{\text{lm}} \in \mathbb{R}^{|V| \times d_{\text{model}}}$ denote the LM head. The vocabulary projection for layer $\ell$ is given by:
\begin{equation}
L^{(\ell)} = W_{\text{lm}} \, W_{\text{down}}^{(\ell)}
\end{equation}

Let $w_i^{(\ell)}$ denote the $i$-th value vector (column of $W_{\text{down}}^{(\ell)}$). The corresponding vocabulary projection is:
\begin{equation}
\ell_i^{(\ell)} = W_{\text{lm}} \, w_i^{(\ell)}
\end{equation}

This vector $\ell_i^{(\ell)}$ represents the contribution of the $i$-th FFN component to the vocabulary logits, consistent with the interpretation of FFN layers as additive updates in vocabulary space.

For each value vector, we extract the top-$k$ tokens which provide an interpretable characterization of the semantic direction represented by $w_i^{(\ell)}$.

\paragraph{Concept Identification via Similarity.}
Given a target concept $c$ (e.g., \textit{fast}, \textit{slow}), we construct a concept vector $v_c$ from the embeddings of modifier words. We then compute cosine similarity between each projected value vector and the concept:
\begin{equation}
\text{sim}((\ell,i), c) =
\frac{L_{\ell,i} \cdot v_c}{\|L_{\ell,i}\| \, \|v_c\|}
\end{equation}

We select the top-$p$ value vectors with highest similarity scores as concept-aligned features. We restrict selection to middle-to-late layers (e.g., $\ell > 16$) to capture higher-level semantic representations relevant for action planning.

\paragraph{Activation Steering.}
Let $S$ denote the set of selected indices corresponding to a target concept. Steering is performed by modifying the corresponding activation coefficients $a_i$ during inference.

\textbf{(1) Replacement (baseline):}
\begin{equation}
a_i' =
\begin{cases}
\alpha & \text{if } i \in S \\
a_i & \text{otherwise}
\end{cases}
\end{equation}

\textbf{(2) Scaled modulation (our variant):}
\begin{equation}
a_i' =
\begin{cases}
\alpha \, a_i & \text{if } i \in S \\
a_i & \text{otherwise}
\end{cases}
\end{equation}

The steered FFN output becomes:
\begin{equation}
\mathrm{FFN}_{\text{steered}}(x) =
\sum_{i=1}^{d_{\text{ff}}} a_i' \, w_i
\end{equation}

This approach treats down-projection vectors as semantic directions and modulates their contribution through activation coefficients. However, individual vectors are often polysemantic, meaning they encode multiple unrelated concepts. As a result, direct manipulation of these activations can lead to unintended behavioral effects.

\subsection{Additional Experimental Results and Analysis}
\label{sec:additional_exp}

We provide additional analysis of the effects of steering on task performance, execution time, and reliability across different OpenVLA configurations. We include both aggregate and task-level evaluations together with sensitivity analysis over steering strength. We also present results for steering at layer 30 and for steering multiple layers jointly.

\subsubsection{Results across Different Layers}

We apply weight-based steering at layer 30 and further investigate whether combining edits across layers 30 and 31 produces additional benefit. The combined intervention produces results comparable to those obtained from individual layer edits. This indicates that the relevant behavior is already captured at a single layer and that multi-layer steering provides limited additional improvement.

\begin{table*}[!htbp]
\centering
\small
\begin{tabular}{c c p{3.2cm} p{3cm} p{3cm}}
\toprule
\textbf{Layer} & {Strength} & \textbf{Task Success Rate (\%)} & \textbf{Average Time for 10 Tasks (s)} & \textbf{Average Improvement (s)} \\
\midrule
NA & 0  & 46 & 10.54 &        \\
30 & 15 & 54 & 9.427  & -1.108 \\
30 & 25 & 54 & 9.284 & -1.251 \\
30 and 31 & 12.5 @ layer 30 and 15 @ layer 31 & 40 & 10.5075 & -0.3105 \\
\bottomrule
\end{tabular}
\vspace{5pt}
\caption{Task Performance Metrics by Strength - Concept Fast across different layers and combining multiple layers. The first row indicates the unsteered baseline.}
\label{tab:performance}
\end{table*}

\subsubsection{Task-wise Effects of Slow Steering}

\begin{figure}[!htbp]
    \centering
    \includegraphics[width=0.8\linewidth]{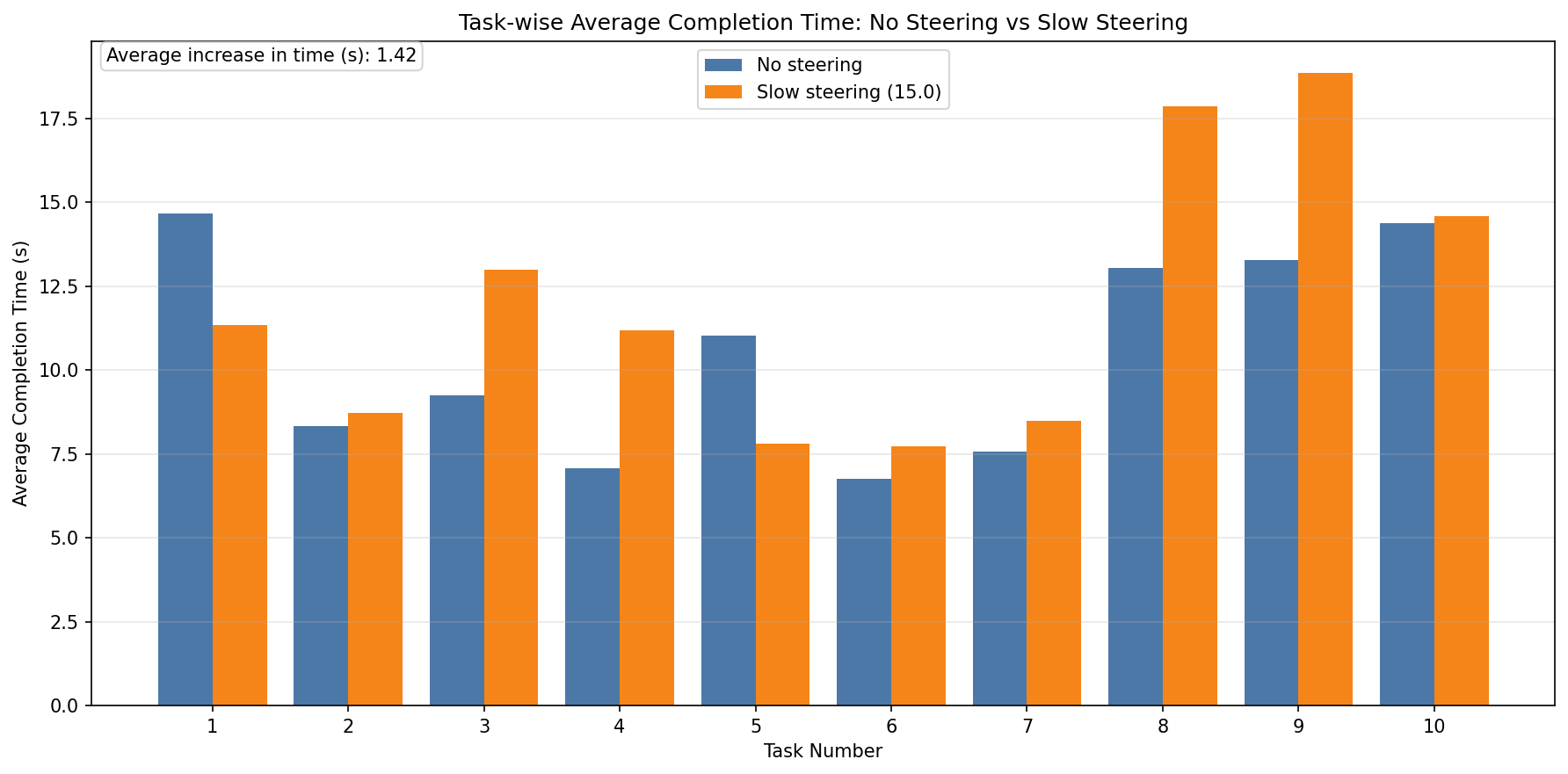}
    \caption{Task-wise completion time comparison between no steering and slow steering. Model: OpenVLA}
    \label{fig:taskwise_slow}
\end{figure}

Figure~\ref{fig:taskwise_slow} compares task-wise completion times between the baseline and the slow steering condition for OpenVLA with a steering strength of 15. Slow steering increases execution time across most tasks. The average increase is approximately 1.42 seconds, which shows that the steering mechanism can reliably modulate execution speed.

The magnitude of slowdown varies across tasks. Some tasks show only small changes in completion time, while a few exhibit slight decreases in execution time. This indicates that sensitivity to steering signals depends strongly on the task structure and execution dynamics.

\subsubsection{Time Improvement vs Steering Strength}

\begin{figure}[!htbp]
    \centering
    \includegraphics[width=0.7\linewidth]{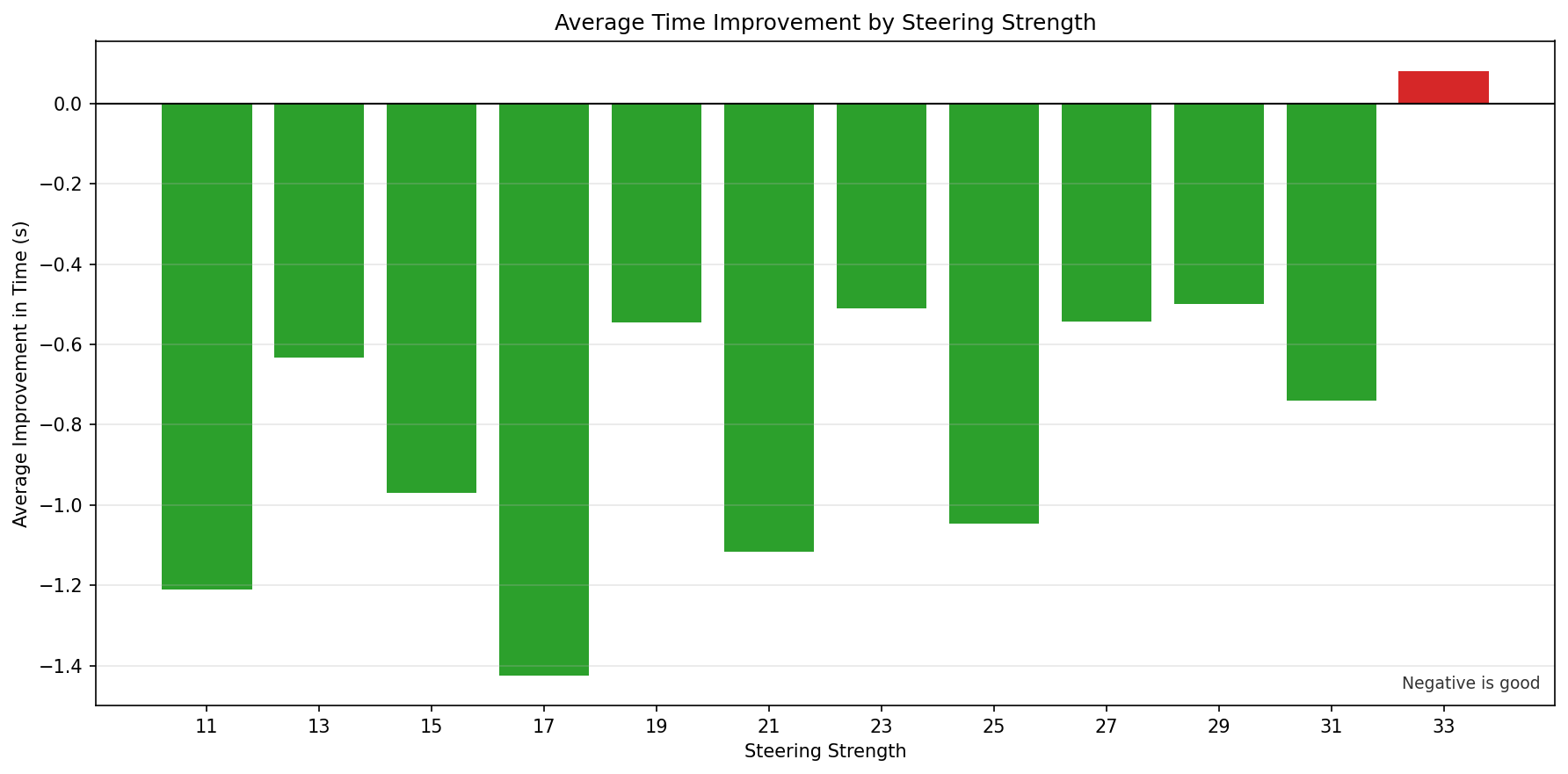}
    \caption{Average time improvement as a function of steering strength. Negative values indicate faster execution. Model: OpenVLA, SAE Steering, Target Concept: Fast.}
    \label{fig:time_improvement}
\end{figure}

Figure~\ref{fig:time_improvement} shows the relationship between steering strength and execution speed improvement. The speed improvement is computed only over successful trials.

The results do not show a monotonic relationship between steering strength and execution speed. The best performance occurs at steering strength 17, which achieves an average reduction in completion time of nearly 1.4 seconds. Beyond this point, the gains begin to diminish and higher steering strengths reduce overall performance.

At very high steering strengths such as $\alpha = 33$, execution becomes slower and task reliability decreases. When the steering strength exceeds this range, the model collapses and task success approaches 0\%. These results indicate the presence of an optimal steering regime that balances speed improvement and policy stability.

\subsubsection{Effect of Steering Strength on Reliability and Speed}

\begin{figure}[!htbp]
    \centering
    \includegraphics[width=0.8\linewidth,height=0.4\textheight,keepaspectratio]{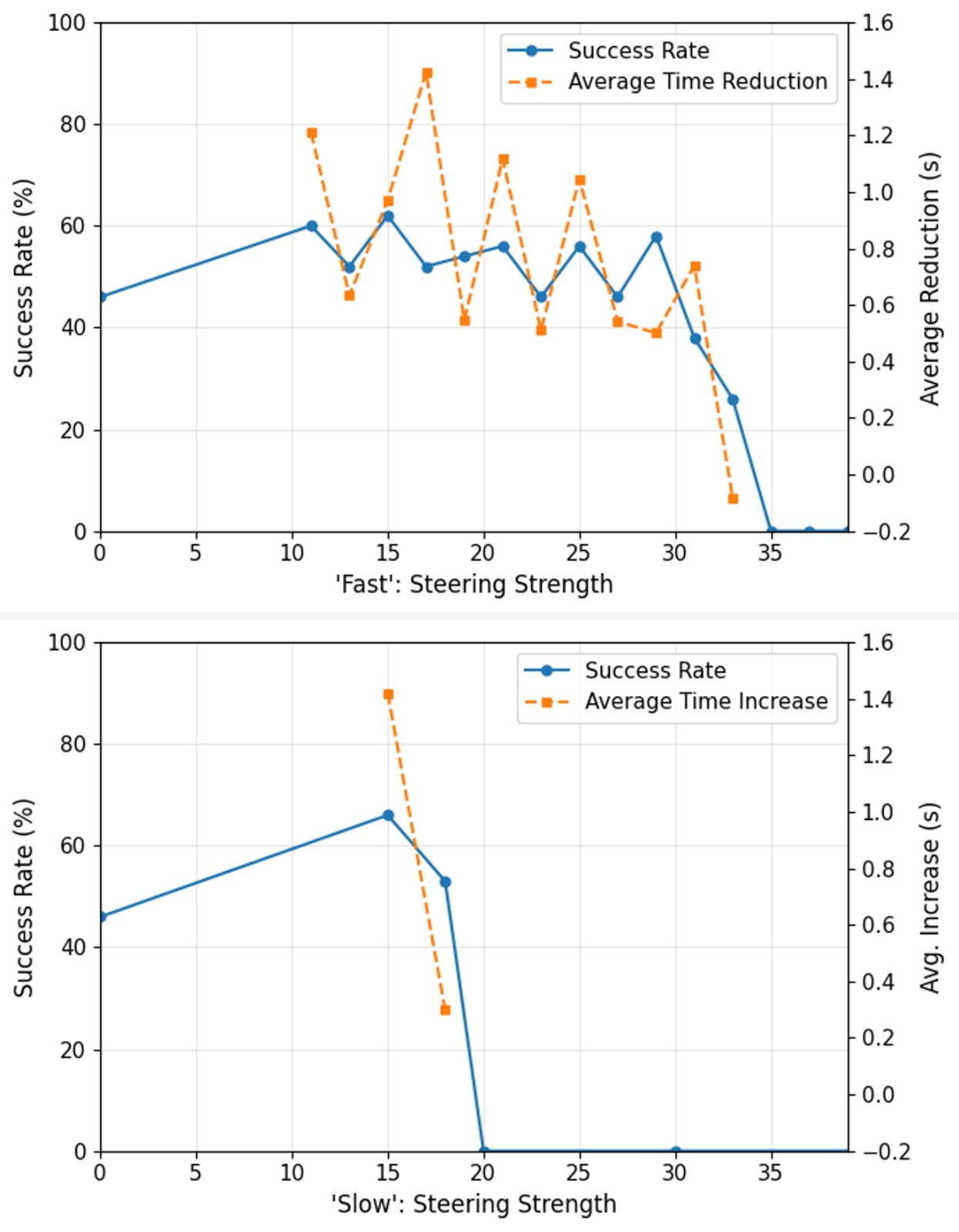}
    \caption{Task success rate and execution time as a function of steering strength $\alpha$. Model: OpenVLA, SAE Steering, Target Concept: Fast.}
    \label{fig:alpha_analysis}
\end{figure}

Figure~\ref{fig:alpha_analysis} shows how task success rate and execution time vary with steering strength $\alpha$.

At low and moderate steering strengths ($\alpha \leq 30$), task success remains relatively stable while execution time improves modestly. It is interesting to note that both success rate and execution time improve in this range for various values of steering strength. At high steering strengths ($\alpha \geq 35$), the policy collapses completely and task success drops to 0\%. These results highlight a limitation of strong activation steering. Excessive interventions disrupt the learned representations and eventually destroy stable task execution.

\subsubsection{Prompt based Steering Ablation Study}
\paragraph{Task Success Rates and Time Trade-offs}

\begin{figure}[!htbp]
    \centering
    \includegraphics[width=0.8\linewidth]{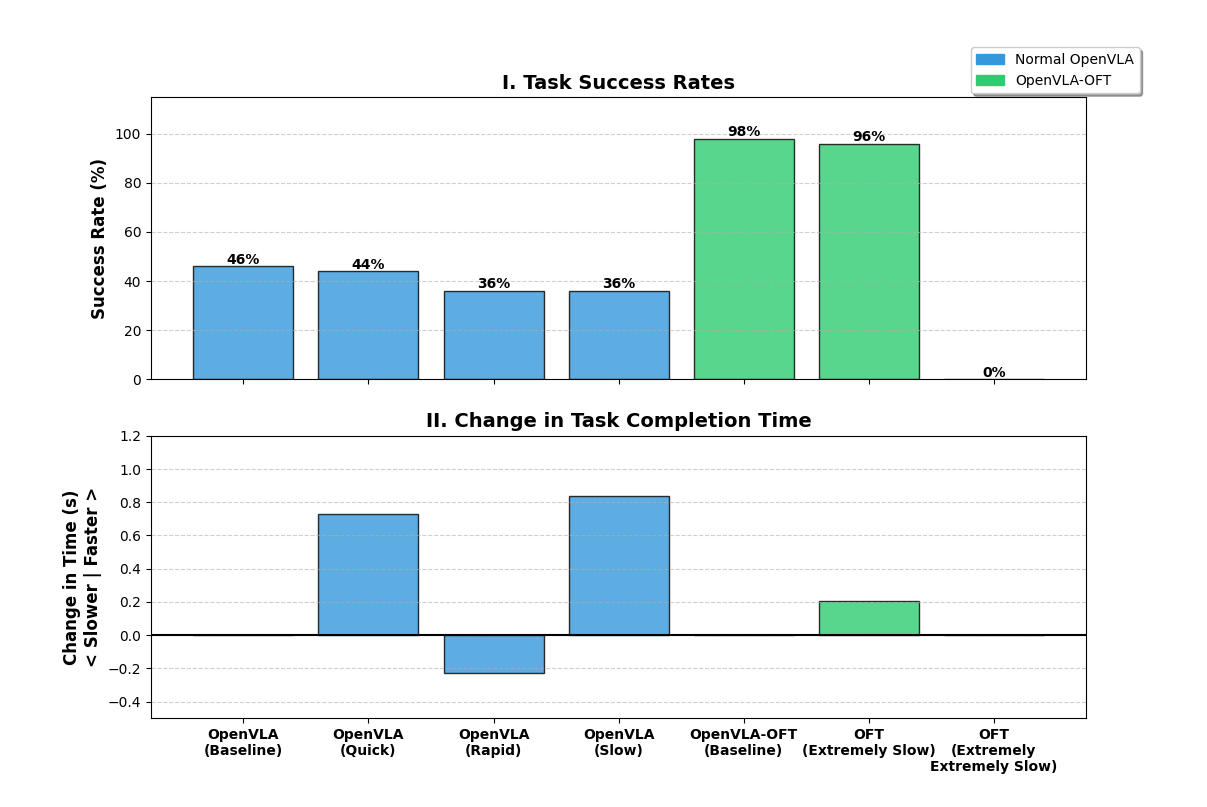}
    \caption{Task success rates and corresponding changes in completion time for prompt based steering}
    \label{fig:success_rates}
\end{figure}

Figure~\ref{fig:success_rates} presents task success rates and completion time changes for prompt-based steering with different adverb modifiers. The experiments include modifiers such as \textit{quick}, \textit{rapid}, \textit{slow}, and \textit{extremely slow} used as either prefixes or suffixes.

Prompt-based steering alone reduces success rates in OpenVLA, with performance typically ranging between 36--44\%. OpenVLA-OFT collapses completely with the modifier ``extremely extremely slow'', where task success drops from 98\% to 0\%.

The modifiers \textit{fast} and \textit{rapid} have little effect on OpenVLA-OFT execution time or task success. This is likely because the OFT policy is already optimized for faster execution through continuous action outputs and action chunking. These results suggest that motion-related adverbs are not strongly grounded in the policy behavior of the model.

\subsubsection{Overall Completion Time Across Methods}

\begin{figure}[!htbp]
    \centering
    \includegraphics[width=0.7\linewidth]{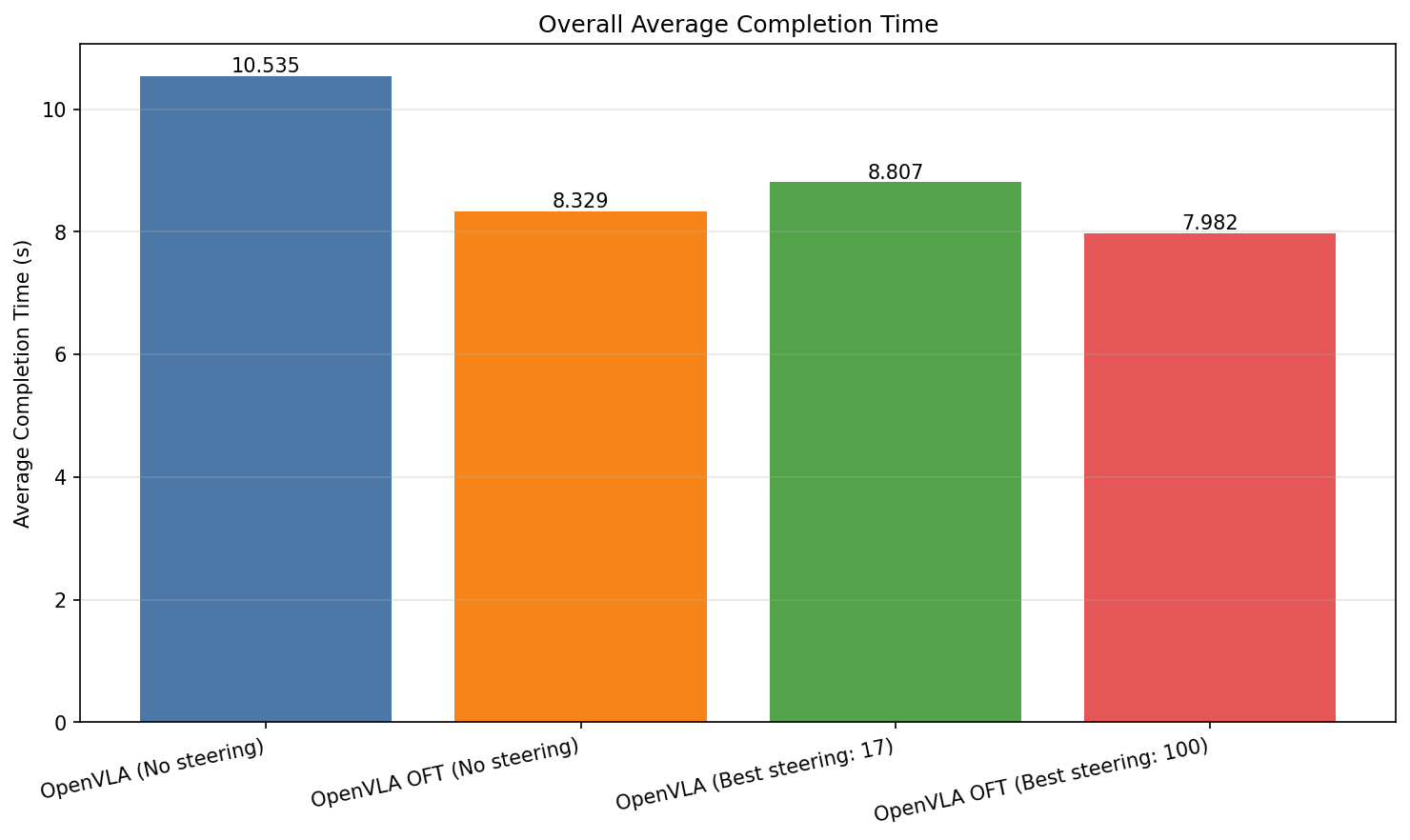}
    \caption{Overall average task completion time across different configurations. Target concept: Fast}
    \label{fig:overall_time}
\end{figure}

Figure~\ref{fig:overall_time} summarizes the average completion time across all 10 tasks under four configurations: OpenVLA without steering, OpenVLA-OFT without steering, OpenVLA with SAE-based steering at a steering strength of 17, and OpenVLA-OFT with SAE-based steering at a steering strength of 100.

OpenVLA-OFT without steering already improves execution efficiency over the base OpenVLA model due to continuous action outputs and action chunking. Applying steering further reduces execution time for both models.

OpenVLA-OFT with SAE steering achieves the strongest improvement in execution time with a best average time of 7.982 seconds compared to the 10.535 seconds and 8.329 seconds taken by OpenVLA and OpenVLA-OFT without steering respectively. These results show that SAE-based steering can complement architectural improvements and produce additional gains in execution efficiency.

\subsubsection{Summary of Findings}

Across all experiments, steering consistently modulates execution speed in VLA models, though the effects depend strongly on steering strength and method. The results also show that single-layer steering is generally sufficient, with multi-layer interventions providing little additional benefit.

The experiments also reveal a clear trade-off between steering strength, execution speed, and task success. Moderate steering strengths improve efficiency while maintaining stable behavior, whereas excessively strong interventions lead to instability and policy collapse. These findings motivate the use of structured representation learning methods such as SAEs for controllable behavior modulation in vision-language-action models.

\subsection{Visualization of SAE Latent Directions}

\begin{figure}[!htbp]
    \centering
    \includegraphics[width=0.9\linewidth]{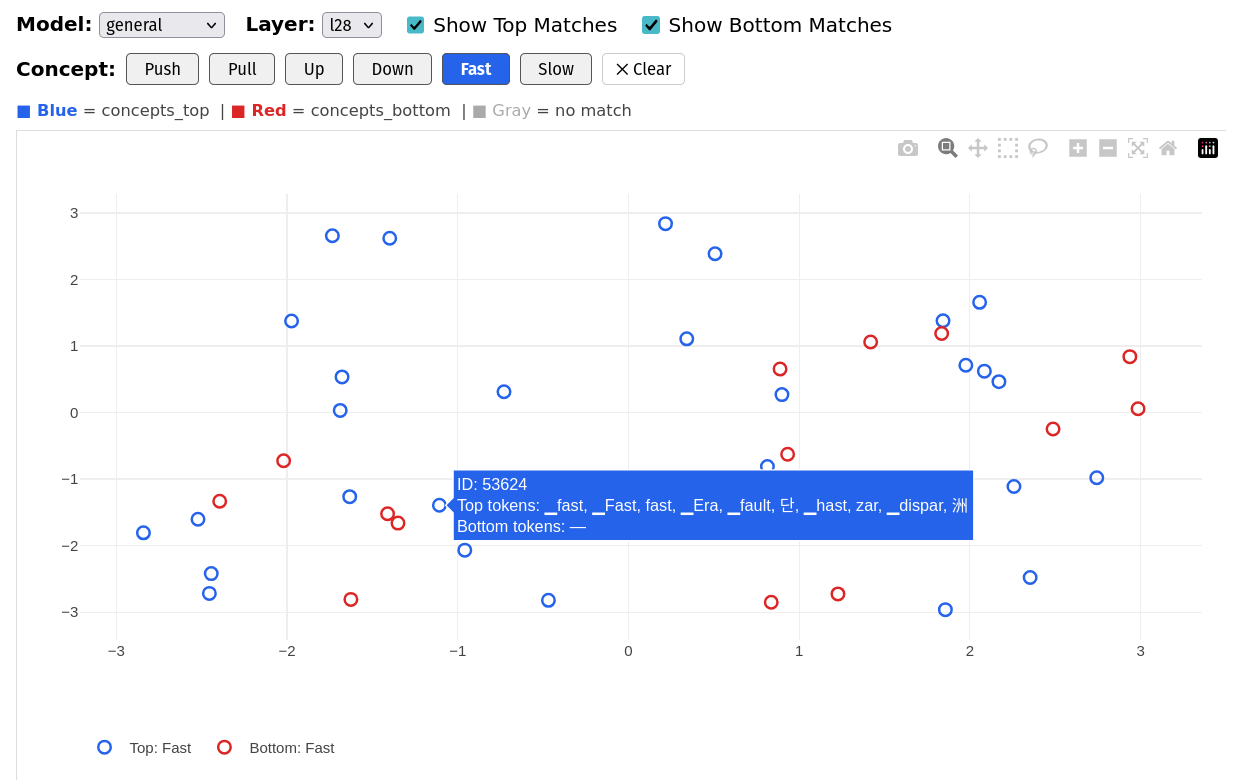}
    \caption{Visualization of SAE latent decoder directions for a selected transformer layer. Points correspond to individual SAE features are arranged using a two-dimensional embedding of decoder directions $d_f \in \mathbb{R}^{d_{\text{model}}}$. These two-dimensional embeddings are obtained through UMAP. Blue points indicate features whose top projected tokens align with the selected concept (\textit{Fast}), while red points indicate features whose bottom projected tokens align with the concept. Gray points denote features without significant alignment.}
    \label{fig:neuronpedia}
\end{figure}

Figure~\ref{fig:neuronpedia} is a screen capture from our tool which visualizes SAE latent feature neurons (decoder directions) for a selected transformer layer. Each point corresponds to an individual SAE feature and is arranged using a two-dimensional embedding of the associated decoder direction $d_f \in \mathbb{R}^{d_{\text{model}}}$. Features are colored according to their alignment with a selected semantic concept after projection through the language-model head. Blue points denote features whose top projected tokens align with the target concept (\textit{for example, fast}), while red points denote features whose bottom projected tokens align with the same concept. Gray points indicate features without significant alignment.

Figure~\ref{fig:neuronpedia} illustrates that concept-associated features are distributed throughout the representation space rather than concentrated within a single localized region, suggesting that semantic concepts are encoded across multiple sparse latent directions recovered by the SAE decomposition.

The visualization interface supports OpenVLA and OpenVLA-OFT models (OpenVLA versions: baseline and fine-tuned on LIBERO-10, OpenVLA-OFT: fine tuned on LIBERO-10) for transformer layers 27 through 31. We focus on the last layers specifically, since this is where higher-level  semantic representations are more prominent. The analyzed concepts include motion-relevant attributes such as \textit{Push}, \textit{Pull}, \textit{Up}, \textit{Down}, \textit{Fast}, and \textit{Slow}, which are used for the steering experiments in the paper.

\subsection{Trajectory-Level Analysis}
\label{sec:trajectory_analysis}

\subsubsection{Out-of-Bounds Behavior Under Extreme Steering}

\begin{figure}[!htbp]
    \centering
    \includegraphics[width=0.85\linewidth]{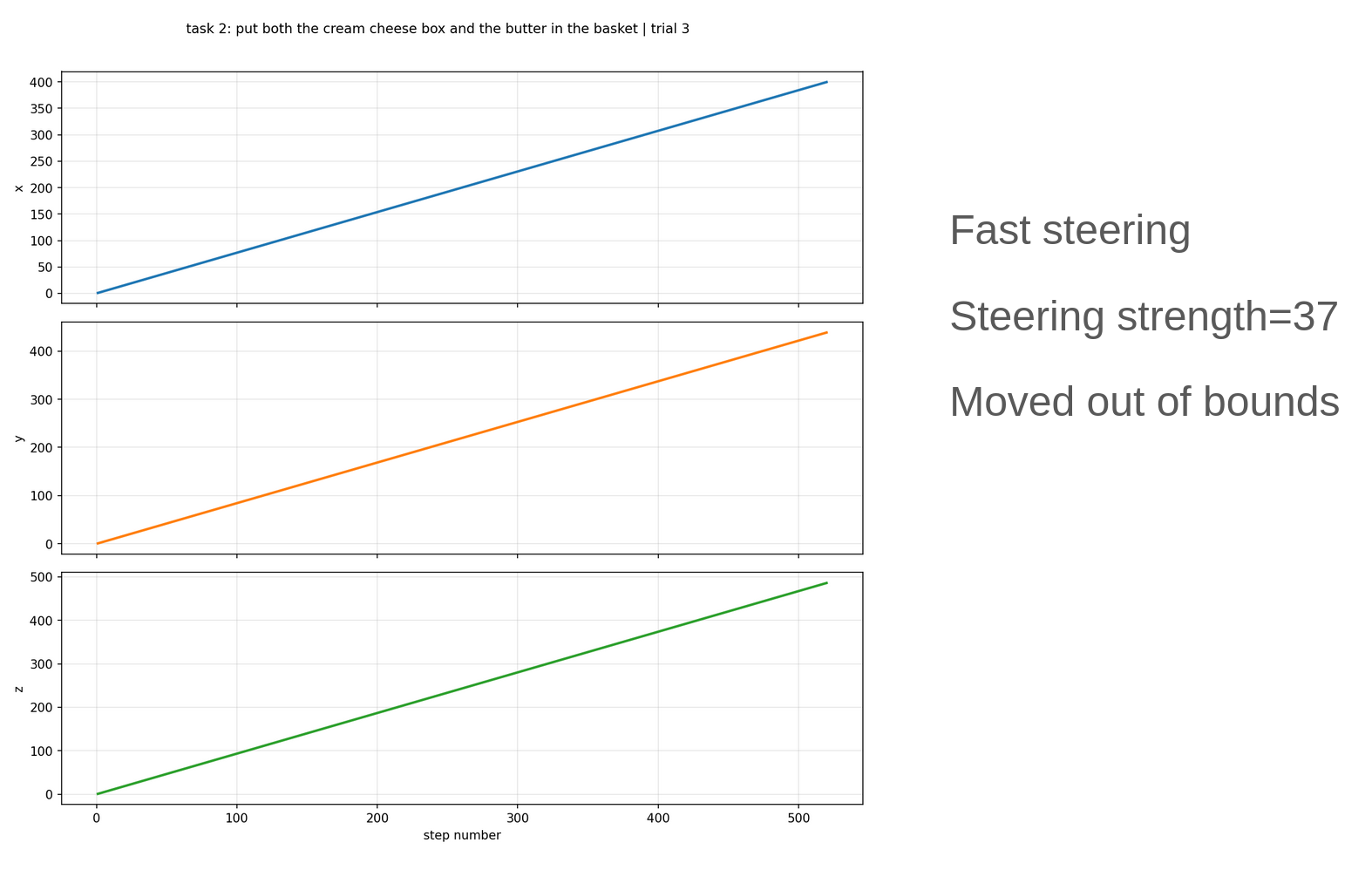}
    \caption{Example trajectory under extreme steering ($\alpha=37$) showing unbounded motion. Model: OpenVLA, SAE Steering.}
    \label{fig:out_of_bounds}
\end{figure}

Figure~\ref{fig:out_of_bounds} shows a representative trajectory of the robot in all 3 axes of motion under extreme steering. The robot end-effector moves continuously along all axes and eventually leaves the valid workspace. This happens quite quickly and the robot is seen to have random motion afterwards. It does not complete the task in the given time.

\subsubsection{Effect of Steering on Trajectory Efficiency}

\begin{figure}[!htbp]
    \centering
    \includegraphics[width=0.9\linewidth]{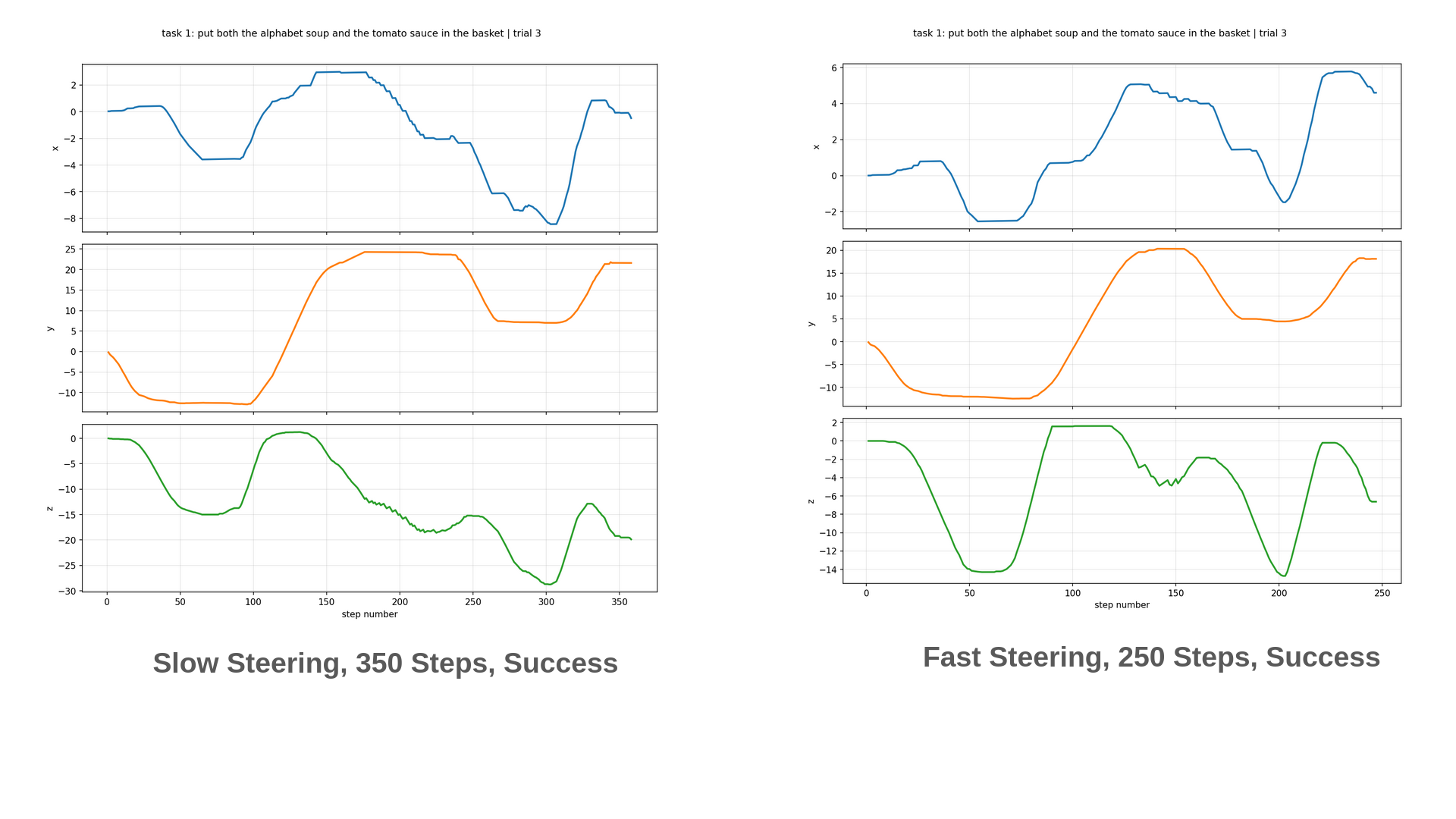}
    \caption{Comparison of trajectories under slow and fast steering (successful executions). Model: OpenVLA, SAE Steering}
    \label{fig:traj_fast_slow}
\end{figure}

Figure~\ref{fig:traj_fast_slow} compares successful trajectories under slow and fast steering. Slow steering produces longer trajectories and fast steering produces shorter trajectories. But both of them have approximately same shape for the same task, indicating proper steering.

\subsubsection{Comparision of success and failure case trajectories}

\begin{figure}[!htbp]
    \centering
    \includegraphics[width=0.9\linewidth]{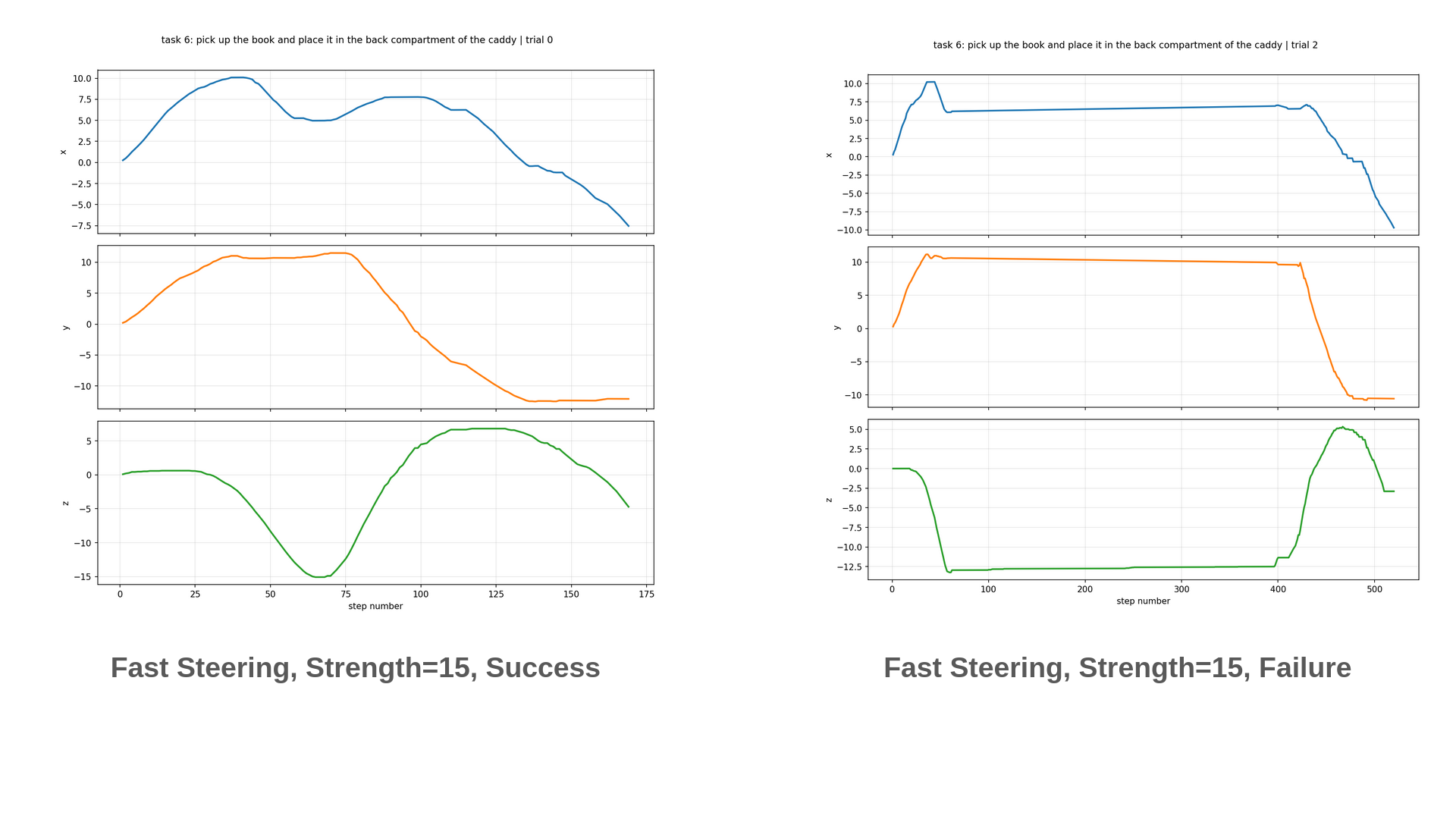}
    \caption{Fast steering ($\alpha=15$): successful vs.\ failed trajectory. Model: OpenVLA, SAE Steering.}
    \label{fig:traj_fast_variability}
\end{figure}

Figure~\ref{fig:traj_fast_variability} compares a success and failure trial of the same task. The success trial has a smooth trajectory, but the failure trial has long steps of near idle state. This is later seen during failure case analysis as when the gripper is struggling to hold the object in question, and occasionally moving forward without gripping the object.

\subsubsection{Failure Characteristics Under Slow Steering}

\begin{figure}[!htbp]
    \centering
    \includegraphics[width=0.9\linewidth]{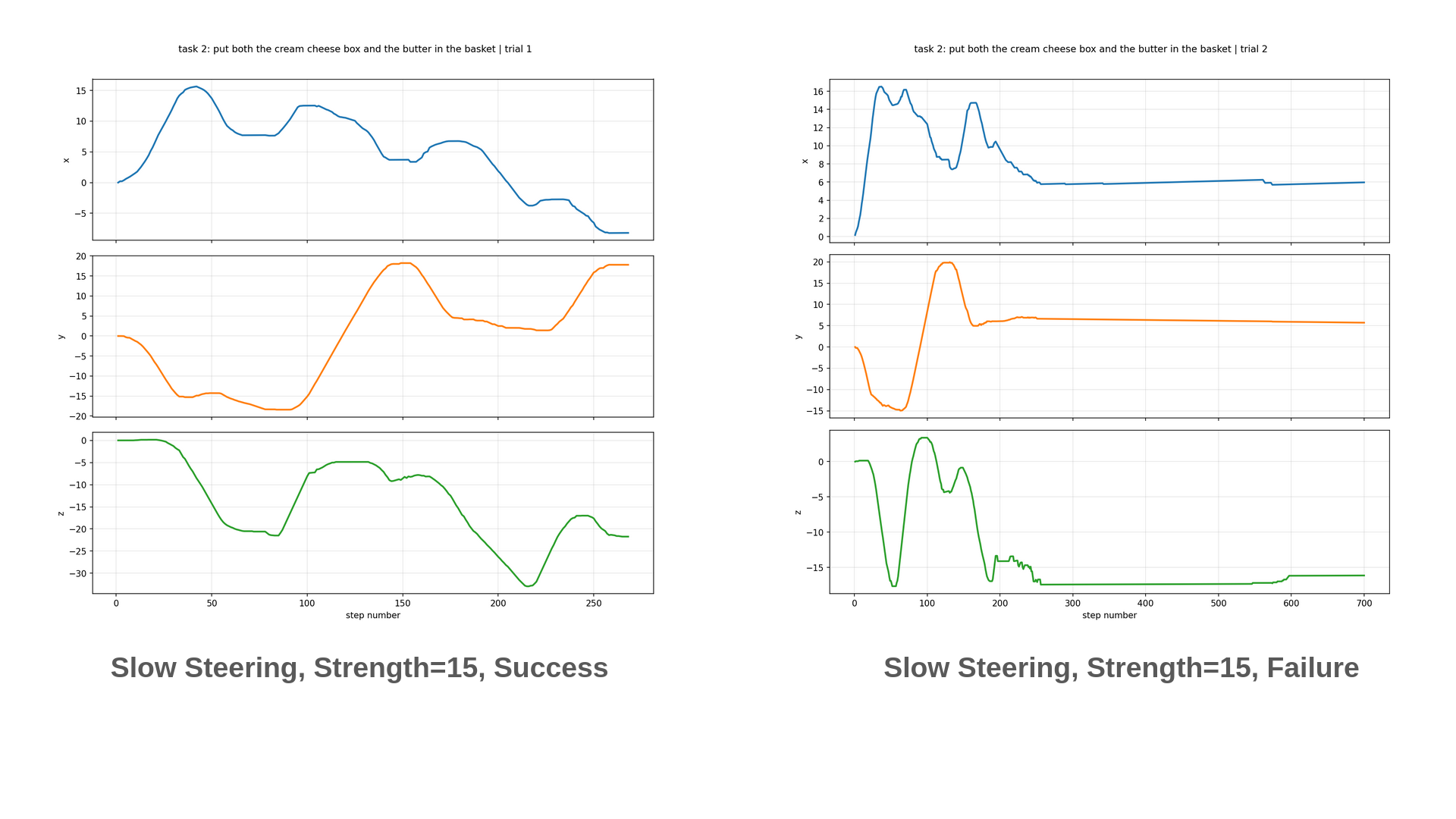}
    \caption{Slow steering ($\alpha=15$): successful vs.\ failed trajectory. Model: OpenVLA, SAE Steering.}
    \label{fig:traj_slow_failure}
\end{figure}

Figure~\ref{fig:traj_slow_failure} shows successful and failed trajectories under slow steering. These plots are similar to the fast steering. This particular plot shows larger fluctuations at the start, likely indicating failure cases such as dropping the object after gripping.

\subsection{Failure Analysis}
\label{sec:failure_analysis}

In this section, we provide a breakdown of failure modes across different steering strengths.

\subsubsection{Failure Mode Distribution Across Steering Strengths}

\begin{figure}[H]
    \centering
    \includegraphics[width=0.9\linewidth]{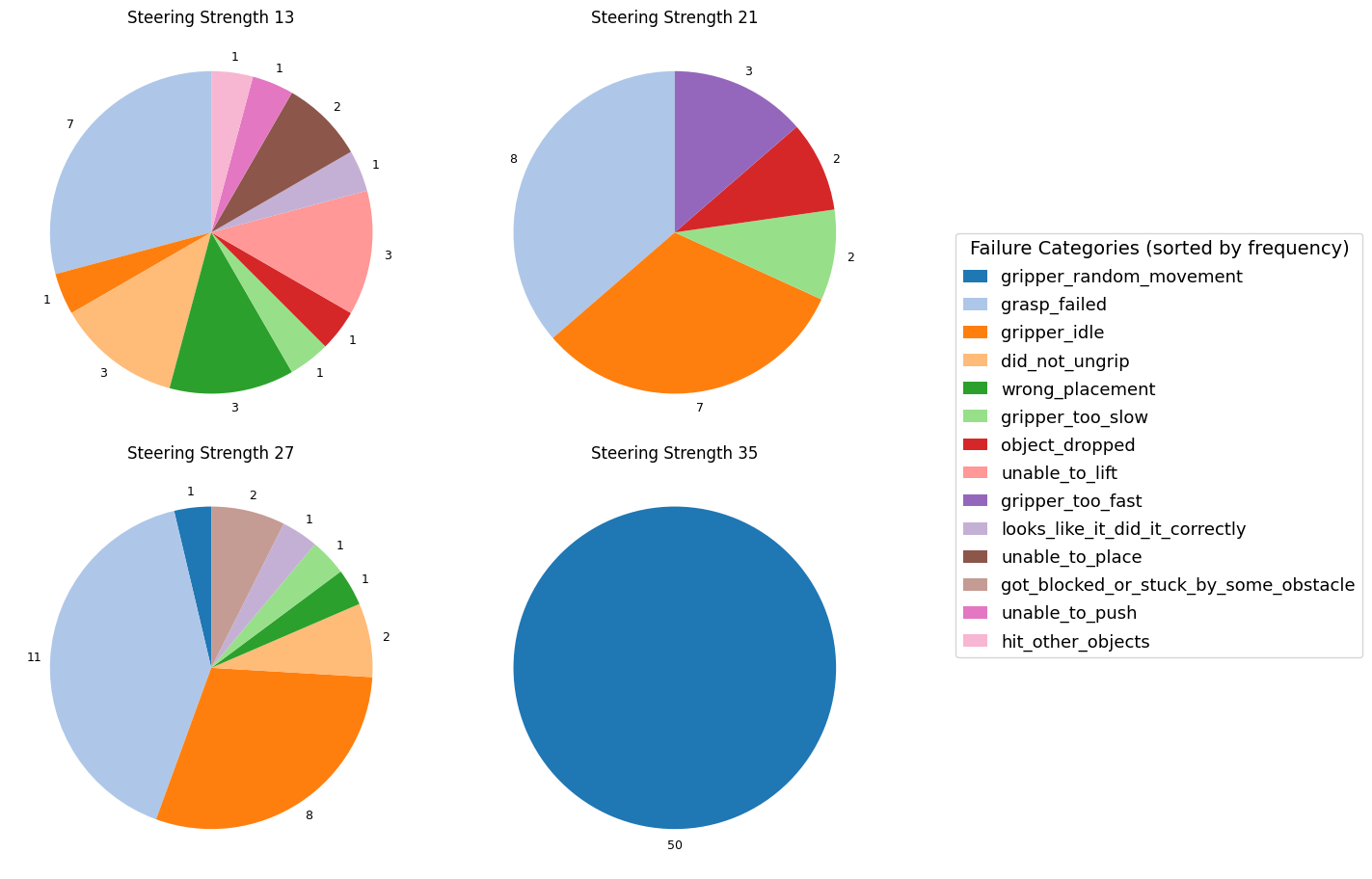}
    \caption{Distribution of failure categories across steering strengths ($\alpha=13,21,27,35$). Model: OpenVLA, SAE Steering, target concept: Fast}
    \label{fig:failure_pie}
\end{figure}

Figure~\ref{fig:failure_pie} shows how failure types change with steering strength. At lower steering magnitudes, failures remain relatively diverse and often preserve partial task structure. As the steering coefficient increases, failures become increasingly dominated by repetitive and degenerate behaviors.

Grasp failure is the most common cause of failure across steering strengths. It starts off at 7 failures at strength 13 and keeps increasing upto 11 at strength 27. Gripper being idle was a failure cause which arose at higher steering strengths, primarily because increased speeds caused trouble in the precise positioning of the gripper around the object. But overall, a variety of broad failure categories were observed.  However, the model collapses at steering strength 35, and the gripper arm starts doing random movements.

\subsubsection{Sub-tasks Pass/Fail Analysis}

\begin{figure}[!htbp]
    \centering
    \includegraphics[width=0.9\linewidth]{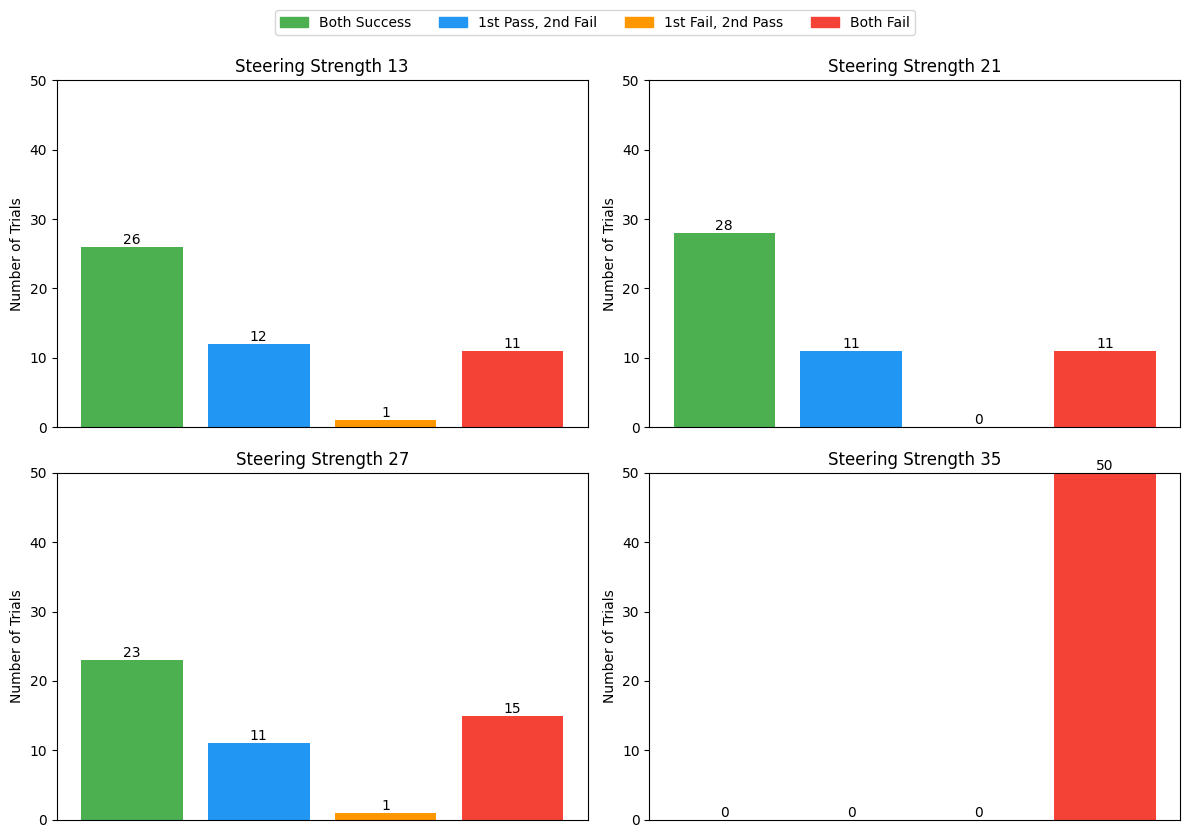}
    \caption{Trial outcome transitions across steering strengths. Model: OpenVLA, SAE Steering, target concept: Fast}
    \label{fig:failure_transition}
\end{figure}

Figure~\ref{fig:failure_transition} categorizes trial outcomes into four groups: both success, task-1 success and task-2 failure, vice-versa, and both failure. At $\alpha=$ 13, 21 and 27, the policy maintains moderate task success with nearly 50\% success. In each of these cases, we can see that task-1 is succeeded in nearly half of the failure trials. Thus only one quarter of the trials have both tasks failed. For $\alpha=$ 35, as discussed earlier, all trials have failed.

\end{document}